\documentclass[11pt, a4paper, logo]{googledeepmind}

\usepackage[authoryear, sort&compress, round]{natbib}
\usepackage{times}
\usepackage{latexsym}
\usepackage{lineno}
\usepackage{subcaption}
\usepackage[utf8]{inputenc}
\usepackage[T1]{fontenc}
\usepackage{hyperref}
\usepackage{url}
\usepackage{booktabs}
\usepackage{longtable}
\usepackage{tablefootnote}
\usepackage{amsfonts}
\usepackage{nicefrac}
\usepackage{microtype}
\usepackage[table,dvipsnames]{xcolor}
\usepackage{xspace}
\usepackage{pifont}
\usepackage{multirow}
\usepackage{graphicx}
\usepackage{listings}
\usepackage{wrapfig}
\usepackage{makecell}
\usepackage{comment}
\usepackage[disable]{todonotes}
\usepackage{enumitem}
\usepackage{amsmath}
\usepackage{titlesec}
\usepackage[most]{tcolorbox}
\usepackage[normalem]{ulem}

\usepackage{tikz}
\usetikzlibrary{arrows.meta, positioning}
\usepackage{algorithm}
\usepackage{algpseudocode}

\colorlet{absframe}{ding}
\definecolor{basegray}{HTML}{7A7F87}

\lstdefinestyle{tasklisting}{
  basicstyle=\footnotesize\ttfamily,
  columns=fullflexible,
  keepspaces=true,
  breaklines=true,
  showstringspaces=false,
  upquote=true
}

\newtcblisting{taskbox}[2][]{%
  breakable,
  listing only,
  listing engine=listings,
  colback=black!1,
  colframe=ding!55,
  boxrule=0.5pt,
  arc=1mm,
  left=1mm,
  right=1mm,
  top=0.5mm,
  bottom=0.5mm,
  title={#2},
  colbacktitle=ding!7,
  coltitle=ding,
  fonttitle=\bfseries,
  listing options={style=tasklisting},
  #1
}

\newcommand{\ourmethod}{MUSEA\xspace}
\newcommand{\mem}{BGM\xspace}

\title{MUSEA: Towards Sample-Efficient Recursive Self-Improvement in Algorithm Synthesis}

\reportnumber{}

\author[1,2,*]{Rui Zhang}
\author[1,*]{Chengzhe Feng}
\author[1]{Jiaqi Cui}
\author[1]{Chengjun Dai}
\author[1,$\dagger$]{Junshao Zhang}
\author[1]{Hong Zhu}

\affil[1]{DingTalk, Alibaba Group}
\affil[2]{City University of Hong Kong}

\begin{abstract}
AI for AI (AI4AI) enables AI systems to participate directly in building and improving AI itself, with algorithm synthesis emerging as a prominent application where large language model (LLM) agents write, test, and iteratively evolve executable algorithms.
Yet existing frameworks remain highly sample-inefficient, generally lacking explicit task planning and candidate assessment prior to implementation as well as effective mechanisms for self-improvement during search.
We propose \ourmethod{} (\uline{Mu}lti-Agent \uline{S}elf-\uline{E}volution for \uline{A}lgorithm Synthesis), a framework toward sample-efficient recursive self-improvement (RSI) in algorithm synthesis.
\ourmethod{} coordinates specialized agents for proposal generation, assessment, and implementation within a tree-search loop.
To support self-improvement during search, Branch--Global Memory (\mem) distills past expansions into compact local and global experience while maintaining a calibrated review rubric, progressively refining both proposal generation and assessment.
Evaluations across mathematical discovery, combinatorial optimization, and machine learning demonstrate promising results with strong sample efficiency.
\end{abstract}

\begin{document}

\maketitle

\begingroup
\renewcommand\thefootnote{}%
\footnotetext{$^*$These authors contributed equally to this work.}%
\footnotetext{$^\dagger$Corresponding author (\texttt{junshao.zhangjs@alibaba-inc.com}).}%
\endgroup

\begin{figure}[!htbp]
  \centering
  \includegraphics[height=0.35\textwidth]{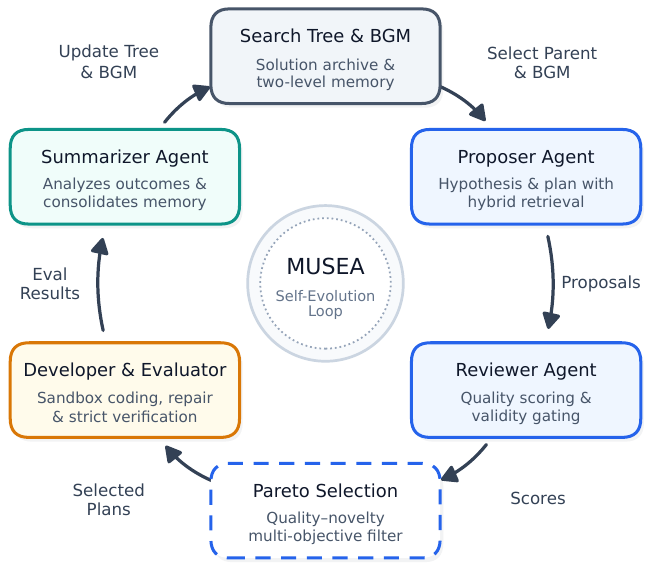}\hspace{2em}%
  \includegraphics[height=0.35\textwidth]{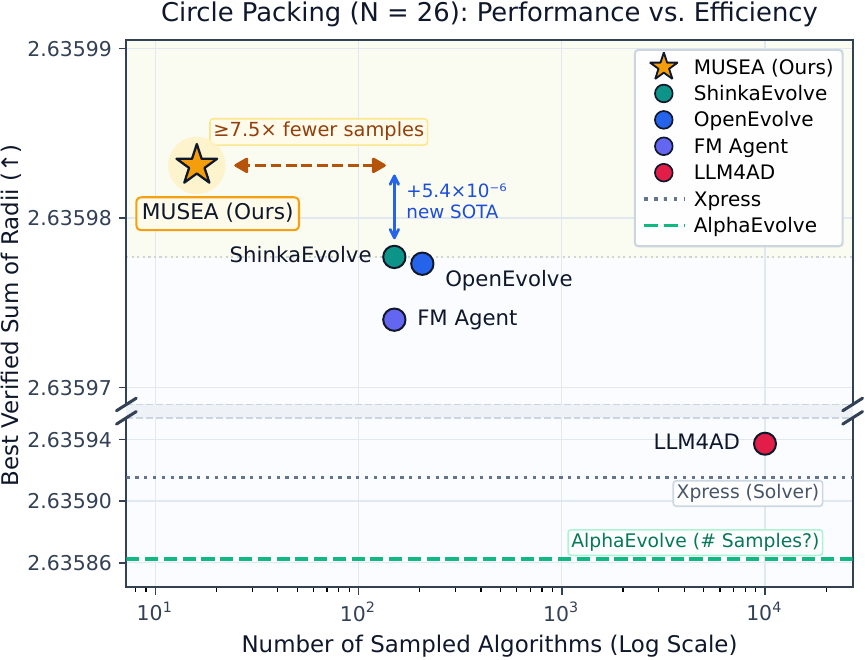}
  \caption{
  \textbf{High-level overview of \ourmethod{}.}
  \emph{Left:} \ourmethod{} coordinates four specialized LLM agents in a closed-loop self-evolution cycle.
  \emph{Right:} On the Circle Packing Problem, \ourmethod{} achieves a new state-of-the-art in fewer than 20 sampled algorithms, demonstrating at least a $7.5\times$ improvement in sample efficiency over prior frameworks.
  }
  \label{fig:overview}
\end{figure}

\section{Introduction}\label{sec:intro}
AI systems are increasingly moving beyond solving fixed tasks to participate directly in building and improving AI itself, an emerging paradigm known as AI for AI (AI4AI)~\citep{yang2026frontis,liu2025alphago}.
A prominent application of this paradigm is algorithm synthesis, where AI agents write executable algorithms, test them against performance evaluators, and iteratively evolve stronger implementations using experimental feedback.
This methodology has proven effective for synthesizing high-performing algorithms across diverse domains, including machine learning~\citep{liu2025alphago,novikov2025alphaevolve,ma2024eureka,yang2025rdagent}, mathematical discovery~\citep{romera2024mathematical,shojaee2025llmsr}, and combinatorial optimization~\citep{liu2024evolution,ye2024reevo,lange2025shinkaevolve}.

Prevailing frameworks for algorithm synthesis use an LLM to generate candidate programs and an iterative search procedure to select and refine them.
Finding a competitive algorithm often requires hundreds or thousands of candidate evaluations. Two features of this search process can limit sample efficiency.
\ding{182} Existing frameworks generally lack explicit task planning and candidate assessment prior to implementation.
When agents translate a task description directly into code, they often leave the rationale for a proposed change implicit, making it difficult to assess whether the change addresses a specific limitation of the parent algorithm.
As a result, even unpromising ideas may consume a full implementation and evaluation cycle before they can be ruled out.
\ding{183} Existing frameworks also lack effective mechanisms for continuous self-improvement over the course of search.
Although they retain evaluated programs in a population or archive, the overall framework does not progressively refine itself according to the target task and search progress.
Consequently, the information gained from earlier evaluations is reflected mainly in which programs are kept, rather than in how subsequent candidates are proposed and assessed.

In this work, we ask a central question: \emph{can an algorithm discovery system become a better discoverer through its own experiments, thereby improving sample efficiency?}
We explore this question as a step toward recursive self-improvement (RSI) in algorithm synthesis~\citep{wu2026ai4ai}.
To this end, we present \textbf{\ourmethod{}} (\uline{Mu}lti-Agent \uline{S}elf-\uline{E}volution for \uline{A}lgorithm Synthesis), a framework that jointly evolves candidate algorithms and the discovery process itself (Figure~\ref{fig:overview}, left).
Rather than using the LLM as a stateless code generator, \ourmethod{} separates task planning, proposal assessment, and algorithm implementation across specialized agents, screening out unpromising directions before costly evaluation.
At the core of its self-improvement loop is Branch--Global Memory (\mem{}), which distills completed expansions into compact local and global experience without feeding raw code trajectories into the context, while continuously calibrating a task-specific review rubric from the gap between predicted review scores and realized execution outcomes.
As search unfolds, \mem{} steadily strengthens both how new proposals are generated and how reliably they are judged, while keeping the ground-truth task evaluator fixed.
Built on an explicit discovery tree with rank-based parent sampling and quality--novelty selection, \ourmethod{} directs the evaluation budget toward promising yet diverse directions.

Our main contributions are summarized as follows:
\begin{enumerate}[leftmargin=*]
    \item We propose \ourmethod{}, a multi-agent self-evolution framework for sample-efficient algorithm synthesis that separates task planning, proposal assessment, and sandboxed implementation on an explicit discovery tree.
    \item We design \mem, a two-level expansion memory tailored to tree-search self-evolution that preserves compact local and global search experience without context bloat or imitation bias, while also maintaining a calibrated task-specific review rubric in global memory to continuously refine both proposal generation and proposal assessment.
    \item We evaluate \ourmethod{} across mathematical discovery, combinatorial optimization, and machine learning. On mathematical discovery and combinatorial optimization benchmarks, \ourmethod{} achieves strong solution quality with substantially higher sample efficiency than prior frameworks, reaching a new state-of-the-art solution on the 26-circle packing benchmark in fewer than 20 sampled algorithms (at least $7.5\times$ higher sample efficiency, Figure~\ref{fig:overview}, right). On a machine learning task, it further demonstrates autonomous discovery capability by finding effective architectures that transfer across scales and outperform human-designed baselines.
\end{enumerate}

\section{Related Work}\label{sec:related}

\subsection{Self-Evolving Agents toward Recursive Self-Improvement}
AI for AI (AI4AI) and self-evolving agents aim to progressively improve agent scaffolds, search strategies, and evaluation criteria toward recursive self-improvement (RSI)~\citep{wu2026ai4ai,wang2026diving}.
Among non-training approaches, STOP~\citep{zelikman2024self} and Promptbreeder~\citep{fernando2023promptbreeder} refine generation scaffolds or prompts, ADAS~\citep{hu2025automated} and AgentSquare~\citep{shang2025agentsquare} search over modular agent designs, the Darwin G\"odel Machine (DGM)~\citep{zhang2026darwin} directly edits its own codebase, and AutoCalibrate~\citep{liu2024calibrating} calibrates LLM scoring criteria from feedback.
Inspired by this harness-evolution perspective, \ourmethod{} brings online harness refinement into algorithm synthesis, progressively improving how candidate algorithms are proposed and assessed over the course of search to raise sample efficiency.

\subsection{Automated Algorithm Design}
Pairing large language models (LLMs) with iterative search has become a standard paradigm in automated algorithm design~\citep{zhang2024understanding}.
Recent work improves sample efficiency through reflective mutation~\citep{ye2024reevo}, parent and novelty-based selection with LLM ensembles~\citep{lange2025shinkaevolve}, diversity-aware or multi-objective selection~\citep{hu2025partition, yao2025multi, zhang2026rethinking}, tree- or bandit-based exploration~\citep{zheng2025monte}, and reinforcement learning~\citep{surina2025algorithm, huang2025calm, wang2025thetaevolve, zhang2026tree}.
Unlike frameworks that treat the LLM mainly as a code-mutation operator, \ourmethod{} decouples task planning, proposal assessment, and sandboxed implementation on a discovery tree while continuously refining its search harness.

\subsection{Memory Management for Iterative Self-Improvement}
General agent memory frameworks manage editable contexts, hierarchical storage, or self-reflections for multi-turn interaction~\citep{zhang2026agentic, packer2023memgpt, madaan2023self, shinn2023reflexion}, whereas evolutionary synthesis methods typically retrieve past programs or coarse reflections from an archive~\citep{ye2024reevo, lange2025shinkaevolve, novikov2025alphaevolve}.
Closely related to our work, Self-Improvement Memory (SIM)~\citep{yu2026self} maintains structured improvement history for the harness optimizer itself rather than retaining only evolved artifacts.
\ourmethod{} adapts this principle to branching algorithm synthesis through Branch--Global Memory (\mem), combining local branch outcomes with global patterns and a calibrated review rubric to simultaneously guide search and proposal assessment without context bloat.

\section{Method}\label{sec:method}
\begin{figure}[t]
  \centering
  \includegraphics[width=\textwidth]{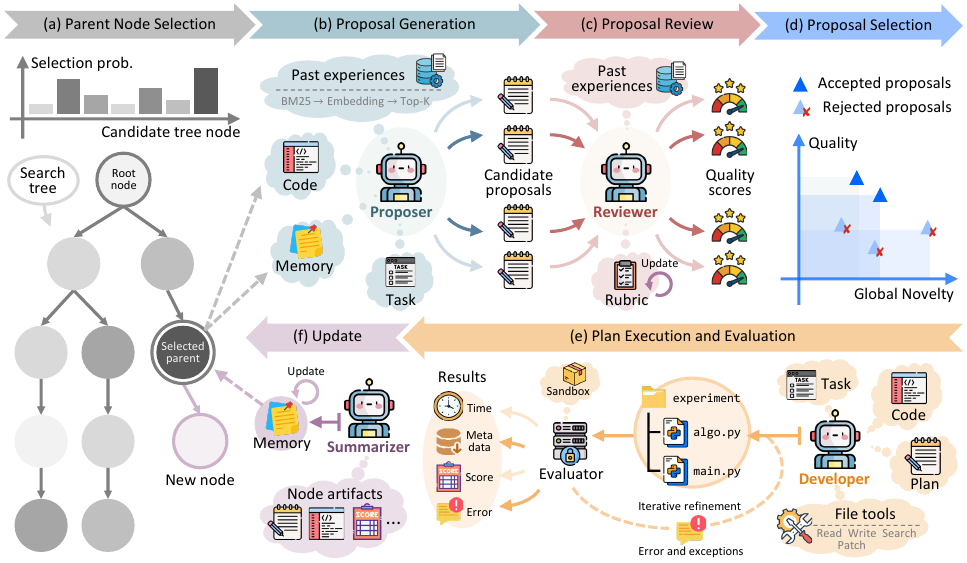}
  \caption{
  \textbf{Overview of \ourmethod{}.}
  \ourmethod{} organizes a tree-search loop coordinated by four LLM agents.
  (a) Each iteration begins by identifying a parent node for further improvement.
  (b) A proposer agent generates multiple proposals for improving the parent node.
  (c) A reviewer agent assesses each proposal from multiple perspectives and aggregates the resulting judgments into quality scores.
  (d) A multi-objective selection mechanism balances proposal quality and novelty, preserving both promising and diverse search directions.
  (e) Given the plan of a selected proposal, a developer agent implements it and evaluates the resulting program in a sandbox.
  (f) Generated artifacts are stored in new child nodes, and Branch--Global Memory is updated.
  }
  \label{fig:method-overview}
\end{figure}

In this section, we introduce \ourmethod{}, a multi-agent self-evolution framework for automated algorithm discovery. 
An overall frameworks is illustrated in Figure~\ref{fig:method-overview}.
\ourmethod{} organizes a search tree and coordinates three agents for iterative algorithm refinement.
The search tree incorporates a set of nodes, each of which stores a refinement record, including the proposal, implementation, execution trajectory, and evaluation results.
At each iteration, \ourmethod{} first identify a parent node as baseline solution to inspire future improvement (Figure~\ref{fig:method-overview}(a), Sec. \ref{sec:parent-node-selection}).
A proposer agent generates multiple refinement proposals, using memory and retrieval tools to consult relevant search experience (Figure~\ref{fig:method-overview}(b), Sec.~\ref{sec:proposal-generation}).
A reviewer agent assesses each proposal from multiple perspectives and produces a quality score (Figure~\ref{fig:method-overview}(c), Sec.~\ref{sec:quality-review}).
A multi-objective selection mechanism then retains proposals that balance quality and proposal novelty, maintaining both promising and diverse search directions (Figure~\ref{fig:method-overview}(d), Sec.~\ref{proposal-selection}).
For each selected proposal, a developer agent implements the plan and evaluates the resulting program in a sandbox, iteratively refining the implementation using evaluation feedback (Figure~\ref{fig:method-overview}(e), Sec.~\ref{sec:development}).
Finally, the generated artifacts are stored in new child nodes, and Branch--Global Memory (\mem) is updated asynchronously from completed evaluation outcomes to inform subsequent proposal generation and proposal assessment (Figure~\ref{fig:method-overview}(f), Sec.~\ref{sec:tree-update}).
The complete search loop is summarized in Algorithm~\ref{alg:rd-search} in Appendix~\ref{app:algorithm}.

\subsection{Parent Node Selection}\label{sec:parent-node-selection}
At each iteration, \ourmethod{} selects a node from the current node pool as the parent for the next expansion.
The parent provides the baseline implementation, proposal, and search memory from which new candidates are generated. We use score-based ranking to favor strong parents while retaining a chance of exploring other branches.
Let $\rho_i$ be the rank of node $n_i$ by evaluation score, with $\rho_i=1$ for the highest-scoring node. The next parent is sampled over the node pool with probability $P(n_i) \propto \rho_i^{-\beta}$, where $\beta\geq 0$ controls the strength of exploitation. When $\beta=0$, selection is uniform over the node pool, whereas larger values increasingly favor high-scoring nodes while leaving every node with a nonzero selection probability.

\subsection{Proposal Generation}\label{sec:proposal-generation}
After identifying a parent node, we spawn $N_{\text{gen}}$ proposal generation agents to draft refinement proposals in parallel. 
Each agent is provided with: (i) detailed task-specific descriptions and information; (ii) the parent node's code implementation as well as its proposal content; (iii) tool schemas for requesting additional reference nodes and for retrieving past nodes; and (iv) both branch- and global-level memories summarized by previous iterations.
Each proposal $p_i=(h_i,\pi_i)$ is a structured pair consisting of a \emph{hypothesis} $h_i$ and an ordered implementation \emph{plan} $\pi_i$. The hypothesis states the expected mechanism by which the proposed change can improve the parent and the plan translates that rationale into concrete modifications to the parent implementation.

\paragraph{Retrieval tools.}
Once the node pool contains enough evaluated nodes, the generator may ground its proposals in prior search experience through two retrieval tools. The first issues a keyword query over past hypotheses and fuses BM25 scores with embedding cosine similarities in equal proportion, returning the single most relevant node together with its score. The second returns a reference implementation using either the pool-best node or rank-weighted sampling among the top-scoring nodes. 

\subsection{Proposal Quality Review}\label{sec:quality-review}

Before implementation, each generated proposal is assessed by a reviewer agent conditioned on the parent node, the candidate's proposal, and the task-specific review rubric currently stored in \mem's global memory (Sec.~\ref{sec:tree-update}).
The reviewer agent returns a structured review containing a brief failure analysis and three scores on a $1$--$5$ scale, each accompanied by a grounded rationale (the full initial review rubric is provided in Appendix~\ref{app:initial-rubric}). 
The \emph{expected-impact} score $c^{\mathrm{imp}}$ measures whether the proposal has a plausible causal path to improving the objective. The \emph{feasibility} score $c^{\mathrm{fea}}$ measures whether the plan can be implemented and executed within the task's output and resource constraints, and \emph{validity-risk} $c^{\mathrm{vr}}$ measures compliance with the task's hard constraints and output contract, with larger values indicating lower risk. The rationales are required to refer to concrete evidence, such as the parent's code, an explicit task constraint, or a retrieved prior proposal, rather than to general impressions.

The review is used as a conservative validity gate and as a ranking signal. The gate is applied deterministically after parsing the reviewer's response: a proposal is rejected only when $c^{\mathrm{vr}}=1$, since this score denotes an almost certain contract violation. Proposals with lower expected impact or feasibility but $c^{\mathrm{vr}}>1$ remain eligible for the subsequent multi-objective selection stage, where their review scores are combined with proposal novelty. 

\subsection{Proposal Selection}\label{proposal-selection}

After the review stage, the selector chooses at most $K$ proposals for implementation. Proposals that fail the validity gate are removed before selection. For each remaining candidate $n_i$, we compute a normalized quality score $q_i = (c^{\mathrm{imp}}_i + c^{\mathrm{fea}}_i)/10$ from the two non-gating review dimensions, where $c^{\mathrm{imp}}_i$ and $c^{\mathrm{fea}}_i$ are the reviewer's expected-impact and feasibility scores. 

To preserve search diversity before implementation, we measure novelty using only proposal embeddings. For proposal $p_i=(h_i,\pi_i)$, we embed the concatenated hypothesis and implementation plan as $e_i=\operatorname{Emb}(h_i\Vert\pi_i)$. We define proposal similarity by cosine similarity rescaled to $[0,1]$:
\begin{equation}\label{eq:proposal-sim}
\operatorname{sim}_{\mathrm{prop}}(p_i,p_j)
=\frac{1}{2}\left(1+\frac{e_i^\top e_j}{\lVert e_i\rVert\,\lVert e_j\rVert}\right).
\end{equation}
Let $\mathcal{H}$ contain the proposals associated with previously evaluated nodes. The novelty of a candidate proposal is
\begin{equation}
\nu_i = 1-\max_{p_j\in\mathcal{H}}\operatorname{sim}_{\mathrm{prop}}(p_i,p_j),
\end{equation}
with the maximum similarity set to zero when $\mathcal{H}$ is empty. A high novelty score therefore indicates a proposal that differs from previously explored ideas. This comparison requires neither a candidate implementation nor evaluator-derived behavior.

The selector treats $(q_i,\nu_i)$ as two separate maximization objectives and computes non-dominated Pareto fronts. Complete fronts are accepted in order until the retention budget is reached. If the first overfull front contains more candidates than the remaining slots, we apply maximum marginal relevance (MMR) only within this boundary front. Specifically, each candidate is assigned the score
\begin{equation}
  r_i = \alpha q_i + (1-\alpha)\nu_i
  - \max_{p_j\in\mathcal{S}}\operatorname{sim}_{\mathrm{prop}}(p_i,p_j),
\end{equation}
where $\mathcal{S}$ is the set of proposals already selected within the boundary front, and the redundancy penalty is zero when $\mathcal{S}$ is empty. The candidate with the largest value is selected iteratively until all remaining slots are filled. The trade-off parameter $\alpha\in[0,1]$ controls the relative emphasis on proposal quality and novelty in this tie-breaking step without introducing a third Pareto objective. This separation allows Pareto sorting to retain distinct quality-novelty trade-offs while using MMR only when the development budget requires further truncation.

\subsection{Proposal Implementation}\label{sec:development}

In this stage, we employ a developer agent to implement each proposal retained after proposal selection.
Working inside an isolated workspace initialized with the parent implementation, the developer agent uses basic file tools for reading, writing, patching, and searching to translate the plan into executable code.
Once the implementation is complete, the resulting program is evaluated in a sandbox provided by the evaluator.
If the evaluation succeeds, the evaluator returns the verified performance score.
Otherwise, the evaluator feeds the exception messages and error diagnostics back to the developer agent within the same context, prompting it to diagnose and repair the faulty code.
This evaluation and repair cycle repeats until a valid implementation is obtained or a predefined maximum repair budget is reached, at which point the attempt terminates.

\subsection{Search Tree and Memory Update}\label{sec:tree-update}
After proposal implementation, valid implementations are attached to the selected parent as new child nodes in the search tree.
All evaluated candidates, including invalid attempts, are used to update Branch--Global Memory (\mem) by recording a compact description of each proposed change, its score gain relative to the parent, its validity, and any failure diagnosis.

\paragraph{Branch memory.}
Each parent node maintains a bounded summary of its own expansion history, separating productive changes from degrading or invalid attempts together with their constraint diagnoses.
This local summary helps the proposer build on effective modifications and avoid known pitfalls when expanding the same parent again.

\paragraph{Global memory.}
Across the entire search tree, \mem consolidates recurring changes into productive and low-yield patterns while tracking coverage over coarse strategy categories to highlight underexplored directions for the proposer.

\paragraph{Review rubric evolution.}
As part of online harness evolution, \mem also maintains a self-evolving, task-specific review rubric inside global memory for the reviewer agent.
Periodically, \mem compares each developed candidate's predicted review scores against its actual evaluation outcome, collecting prominent prediction discrepancies (over-optimistic false positives that failed or degraded and underestimated false negatives that achieved gains) alongside confirmed improvements.
These calibration cases are used to revise the task-specific review rubric during the search, so that proposal assessment progressively adapts to the target task.

\vspace{-1em}
\paragraph{Memory reuse.}
Before proposal generation, the proposer receives a compact snapshot combining the selected parent's branch memory with the global summary rather than full historical proposals or source code, preventing context bloat and imitation bias.
In parallel, the reviewer reads the latest evolved review rubric from \mem alongside its base scoring checks, with all \mem updates executed asynchronously so subsequent expansions proceed without stalling.

\section{Experiments}\label{sec:experiments}

In this section, we evaluate \ourmethod{} on four algorithm synthesis tasks spanning three domains: mathematical discovery, combinatorial optimization, and machine learning.
Throughout our experiments, each \emph{sample} counts one candidate search node implemented and evaluated in the sandbox (excluding unimplemented proposals pruned during pre-evaluation review).

\begin{table}[t]
\centering
\caption{Best-verified performance obtained by each method on the Circle Packing problem. Performance is measured by the sum of the radii of the 26 packed circles, where higher values are better.}
\label{tab:circle_packing_strict}
\begin{tabular}{@{}l@{\hspace{2em}}c@{\hspace{2em}}c@{}}
\toprule
Method & Sum of radii ($\uparrow$) & \#Samples ($\downarrow$)\\
\midrule
Best-known\tablefootnote{\url{https://erich-friedman.github.io/packing/}.} & 2.634 & -- \\
\midrule
AlphaEvolve~\citep{novikov2025alphaevolve} & 2.6358625 & Unknown \\
Xpress\tablefootnote{\url{https://www.fico.com/blogs/best-global-optimization-solver}.} & 2.6359155 & Unknown \\
LLM4AD~\citep{liu2024llm4ad} & 2.6359372 & $\approx 10^4$   \\
FM Agent~\citep{li2025fm} & 2.6359740 & $\approx 150$ \\
OpenEvolve~\citep{openevolve} & 2.6359773 & $206$ \\
ShinkaEvolve~\citep{lange2025shinkaevolve} & 2.6359777 & $150$\\
\midrule
\ourmethod{} (w/ Qwen3.7-max) & 2.6359\textbf{831} & $<20$ \\
\ourmethod{} (w/ Gemini-3.8-Flash) & 2.6359\textbf{831} & $<20$ \\
\ourmethod{} (w/ DeepSeek-V4.1-Flash) & 2.6359\textbf{831} & $<20$ \\
\bottomrule
\end{tabular}
\end{table}

\subsection{Mathematical Discovery Problem: Circle Packing Problem}
\paragraph{Task Description.}
The Circle Packing task requires placing exactly 26 non-overlapping circles inside the unit square $[0,1]^2$. A candidate solution specifies the center and radius of each circle. All circles must lie entirely within the square, have non-negative radii, and satisfy the non-overlap constraints. The objective is to maximize the sum of radii, $\sum_{i=1}^{26} r_i$. The evaluator assigns a score of zero to invalid packings and otherwise returns this sum. This formulation follows the geometric packing benchmark used in prior automated algorithm discovery work~\citep{novikov2025alphaevolve}.
OpenEvolve's verifier permits slight circle overlaps within a tolerance of $10^{-6}$. We use a strict verifier that requires exact non-overlap, consistent with AlphaEvolve's official settings.
We evaluate \ourmethod{} with three backbone LLMs, namely Qwen3.7-Max~\citep{yang2025qwen3}, Gemini-3.8-Flash, and DeepSeek-V4.1-Flash, each configured with reasoning effort set to low, and use Qwen3.7-Max as the default backbone for the convergence visualization and ablations below.

\begin{figure}[t]
  \centering
  \begin{subfigure}[t]{0.51\linewidth}
    \centering
    \includegraphics[width=\linewidth]{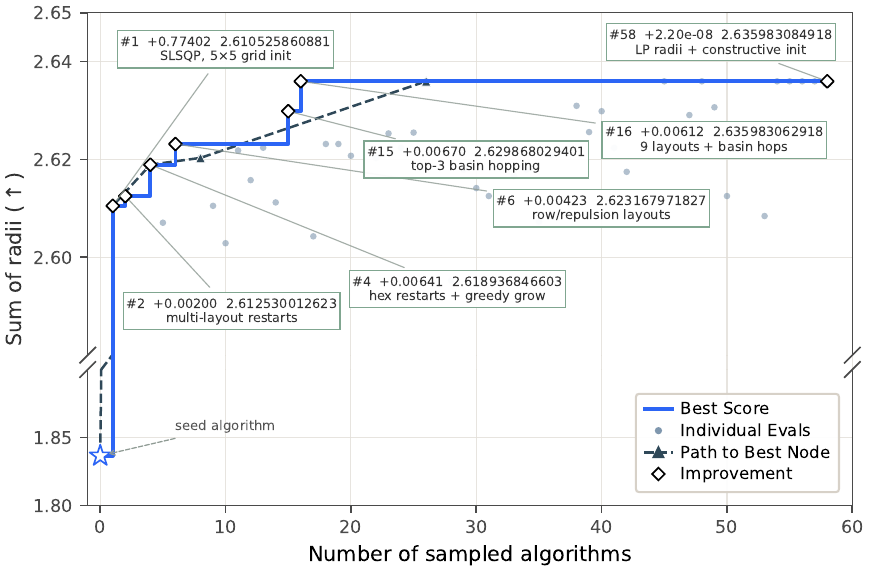}
    \caption{Convergence curve on Circle Packing.}
    \label{fig:circle-packing-curve}
  \end{subfigure}\hfill
  \begin{subfigure}[t]{0.48\linewidth}
    \centering
    \includegraphics[width=\linewidth]{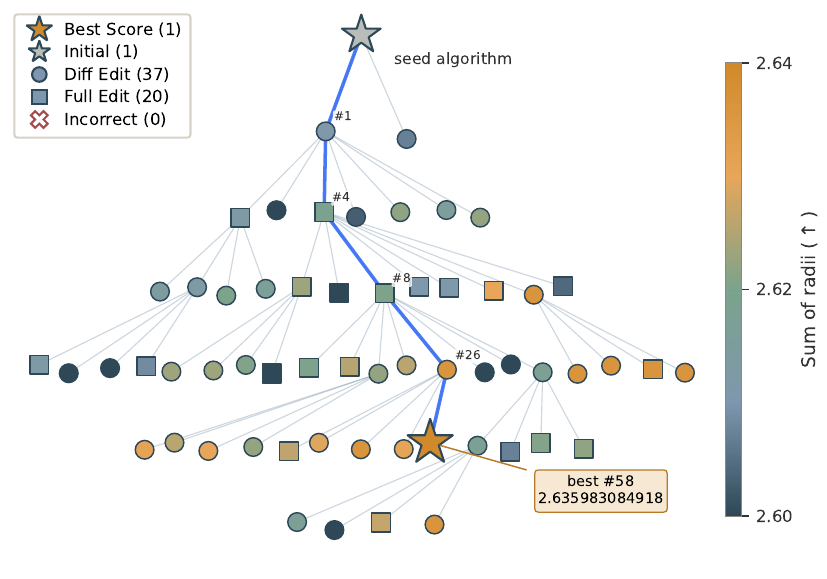}
    \caption{Evolution tree on Circle Packing.}
    \label{fig:circle-packing-tree}
  \end{subfigure}
  \caption{Visualization of \ourmethod{} on Circle Packing. (a) Convergence curve for the first 58 sampled algorithms. Performance is measured by the sum of radii, with higher values indicating better solutions.
  \ourmethod{} reaches the state-of-the-art result after only 16 samples and achieves a slight further improvement at sample 58.
  (b) Evolution tree for the first 58 sampled algorithms, showing how the seed algorithm undergoes iterative refinement and ultimately reaches the state-of-the-art result.
  }
  \label{fig:circle-packing}
\end{figure}

\paragraph{Results.}
Table~\ref{tab:circle_packing_strict} compares the performance of different methods on Circle Packing, measured by the sum of the radii of the 26 packed circles, where higher values are better.
\ourmethod{} achieves a state-of-the-art sum of radii of 2.6359831 with fewer than 20 sampled algorithms, demonstrating at least a $7.5\times$ improvement in sample efficiency over the compared frameworks with reported sampling budgets.
Both the solution quality and sample efficiency are reproduced using alternative backbone LLMs, namely Gemini-3.8-Flash and DeepSeek-V4.1-Flash.

Figure~\ref{fig:circle-packing} visualizes the convergence curve and evolution tree for the first 58 sampled algorithms. As shown in Figure~\ref{fig:circle-packing}(a), \ourmethod{} reaches state-of-the-art performance after only 16 samples and achieves a small additional improvement at sample 58.
Figure~\ref{fig:circle-packing}(b) traces the refinement paths from the seed algorithm to the resulting solutions. These paths involve both \textit{Diff-based edits}, which preserve the parent implementation's main idea while introducing targeted changes, and \textit{Full edits}, which substantially reconstruct the code logic to produce a largely new solution. Through successive refinements of these two types, the search ultimately discovers its best solution.

\subsection{Combinatorial Optimization Problems}
We evaluate \ourmethod{} against four open-source frameworks on two combinatorial optimization benchmarks: Online Bin Packing (OBP) and the Traveling Salesman Problem (TSP).

\subsubsection{Task Descriptions}
\paragraph{Online Bin Packing (OBP).}
In OBP, items arrive sequentially and must be assigned to bins immediately, without revisiting earlier assignments.
Each bin has a fixed capacity, and an item can be placed only in a bin with sufficient remaining capacity.
The discovered program receives the item's size and the remaining capacities of feasible bins, then assigns a priority score to each bin. The evaluator places the item in the highest-priority bin. The objective is to minimize the total number of bins used across evaluation instances~\citep{seiden2002online}.

\paragraph{Traveling Salesman Problem (TSP).}
Each TSP instance consists of cities specified by two-dimensional coordinates. The objective is to find a tour that visits every city and minimizes the total tour length.
We consider a constructive setting: starting from a designated city, the discovered node-selection rule chooses one unvisited city at each step until all cities have been visited, after which the tour returns to the starting city~\citep{matai2010traveling}.

\begin{table}[t]
\centering
\caption{Top-1 performance of each method on Online Bin Packing and constructive TSP across three independent runs. Mean and variance are computed across runs for the average number of bins used in OBP and average tour length in TSP over evaluation instances. The best result among the three runs is also reported. Lower values are better for both tasks.}
\label{tab:obp-tsp-results}
\small
\begin{tabular}{@{}lccc@{\hspace{1.5em}}ccc@{}}
\toprule
\multirow{2}{*}{Method} & \multicolumn{3}{c}{Online Bin Packing} & \multicolumn{3}{c}{Constructive TSP} \\
\cmidrule(lr){2-4}\cmidrule(lr){5-7}
& \makecell{\#Sampled\\algorithms} & Mean $\pm$ Var. ($\downarrow$) & Best ($\downarrow$) & \makecell{\#Sampled\\algorithms} & Mean $\pm$ Var. ($\downarrow$) & Best ($\downarrow$) \\
\midrule
FunSearch & 2000 & $2003.3_{\pm 0.7}$ & 2002.2 & 2000 & $6.14_{\pm 0.0057}$ & 6.04 \\
EoH & 2000 & $2005.9_{\pm 2.7}$ & 2003.6 & 2000 & $5.93_{\pm 0.0077}$ & 5.81 \\
OpenEvolve & 2000 & $2017.4_{\pm 293.9}$ & 2004.0 & 2000 & $6.41_{\pm 0.0065}$ & 6.30 \\
ReEvo & 2000 & $2002.5_{\pm 25.1}$ & 1998.6 & 2000 & $6.01_{\pm 0.0253}$ & 5.78 \\
\midrule
\ourmethod{} (Ours) & 100 & $2002.8_{\pm 5.0}$ & 1999.8 & 20 & $5.84_{\pm 0.0033}$ & 5.76 \\
\ourmethod{} (Ours) & 200 & $1999.9_{\pm 0.4}$ & 1999.4 & 100 & $5.79_{\pm 0.0026}$ & 5.76 \\
\ourmethod{} (Ours) & 2000 & $1998.7_{\pm 0.7}$ & 1997.6 & 2000 & $5.76_{\pm 0.0000}$ & 5.76 \\
\bottomrule
\end{tabular}
\end{table}

\subsubsection{Results and Analysis}
Table~\ref{tab:obp-tsp-results} summarizes the top-1 performance on Online Bin Packing and constructive TSP across three independent runs, where lower values are better for both tasks.
We highlight three main findings:
\begin{itemize}[leftmargin=*]
    \item \ourmethod{} consistently outperforms all baselines on both tasks, achieving the strongest mean and single-run performance across the full evaluation budget.
    \item \ourmethod{} delivers substantial sample-efficiency gains. On OBP, it matches the strongest baseline mean at 100 samples and surpasses every baseline mean at 200 samples, using only one-tenth of the sampling budget. On TSP, it outperforms every 2,000-sample baseline with just 20 samples, demonstrating a $100\times$ sample-efficiency advantage.
    \item \ourmethod{} exhibits strong stability across independent runs, maintaining lower run-to-run variance than prior methods on OBP and converging to zero variance on TSP at the full budget.
\end{itemize}
Together, these results show that \ourmethod{} combines strong final solution quality, low variance, and high sample efficiency on both combinatorial optimization tasks.

\subsection{Machine Learning Problem: Linear-Attention Architecture Discovery}
\paragraph{Task Description.}
Linear-attention architectures provide an efficient alternative to standard softmax attention by compressing past information into a recurrent state with linear complexity in sequence length.
Starting from DeltaNet~\citep{yang2024parallelizing}, which updates this state via a delta rule, we apply \ourmethod{} to modify the internal block implementation (such as state updates, gating, normalization, and local token mixing) while preserving causality and linear complexity.
The goal is to discover structural modifications that improve language modeling and downstream zero-shot performance under a fixed training budget.

\paragraph{Experimental Setup.}
Following the two-stage fixed-backbone protocol of ASI-Arch~\citep{liu2025alphago}, we first run architecture search at a \emph{search scale} (8 layers, hidden size 256, 8 attention heads, matching ASI-Arch's nominal 20M DeltaNet configuration) and then evaluate whether the discovered designs transfer to an \emph{expanded scale} (24 layers, hidden size 1024, 8 attention heads, matching ASI-Arch's nominal 340M DeltaNet configuration).
At the search scale, \ourmethod{} samples 200 candidate architectures pretrained on 1B tokens from FineWeb-Edu~\citep{penedo2024fineweb} under a shared training protocol, guided by a composite fitness combining training loss, benchmark accuracy, and an LLM judge score (Appendix~\ref{app:nas-details}).
We track progress using the unweighted mean validation score over the seven ASI-Arch benchmarks, namely ARC-Challenge and ARC-Easy~\citep{clark2018think}, BoolQ~\citep{clark2019boolq}, HellaSwag~\citep{zellers2019hellaswag}, PIQA~\citep{bisk2020piqa}, Social IQA~\citep{sap2019social}, and WinoGrande~\citep{sakaguchi2021winogrande}, evaluated on 500 examples per task at the search scale and on full splits zero-shot at the expanded scale.

\begin{figure}[t]
  \centering
  \begin{minipage}[c]{0.48\linewidth}
    \centering
    \includegraphics[width=\linewidth]{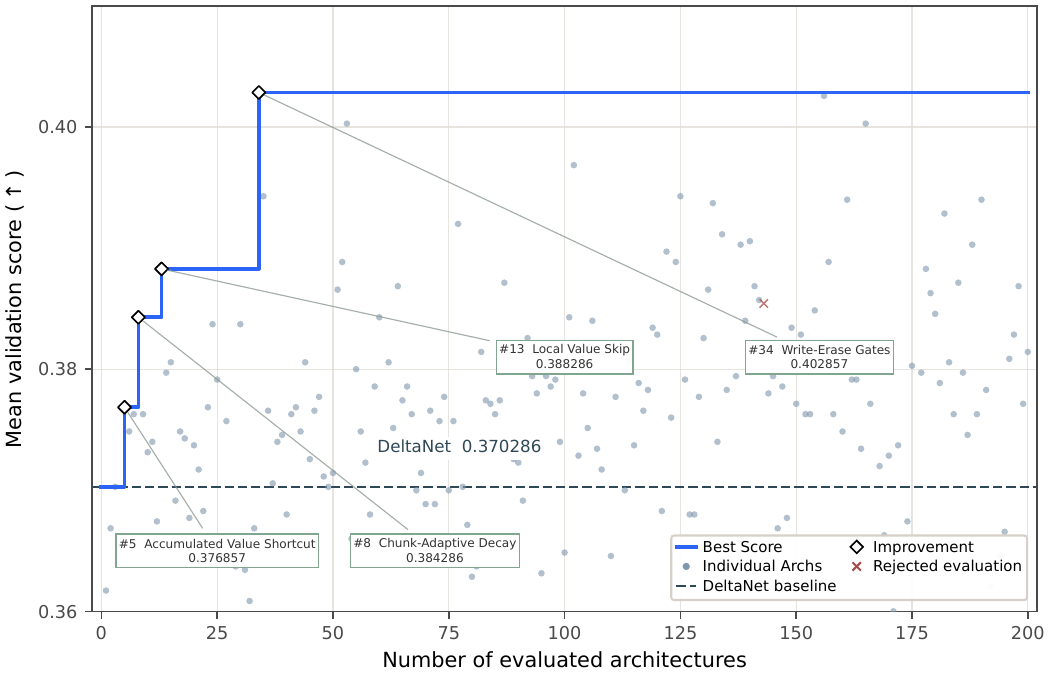}
    \captionof{figure}{Architecture search at the search scale (8 layers, hidden size 256, 8 heads) over 200 sampled candidates (mean validation score across seven benchmarks, plotted as fractions). The solid curve tracks the running best and the dashed line marks DeltaNet.}
    \label{fig:20m-search-convergence}
  \end{minipage}\hfill
  \begin{minipage}[c]{0.5\linewidth}
    \centering
    \captionof{table}{Expanded-scale evaluation of selected architectures discovered at the search scale and retrained at the expanded scale (24 layers, hidden size 1024, 8 heads) on 1B tokens. Mean reports the unweighted zero-shot accuracy across the seven full-split benchmarks, and $\Delta$ denotes the percentage-point gain over DeltaNet under the same backbone and training protocol.}
    \label{tab:local_architecture_results}
    \footnotesize
    \setlength{\tabcolsep}{4pt}
    \resizebox{\linewidth}{!}{%
    \begin{tabular}{lrr}
    \toprule
    Architecture & Mean (\%) $\uparrow$ & $\Delta$ (pp) \\
    \midrule
    DeltaNet & 41.62 & -- \\
    Gated DeltaNet & 42.10 & -- \\
    \midrule
    Chunk Write-Forget & 43.44 & +1.82 \\
    Static Channel Decay & 44.07 & +2.45 \\
    Biased Token Read & 44.03 & +2.41 \\
    Position-Biased Memory Head Scaling & 44.07 & +2.45 \\
    Lagged Memory Gates & 44.08 & +2.46 \\
    \textbf{Query-Scaled Read} & \textbf{44.40} & \textbf{+2.78} \\
    \bottomrule
    \end{tabular}}
  \end{minipage}
\end{figure}

\paragraph{Results at the Search Scale.}
Figure~\ref{fig:20m-search-convergence} shows the search trajectory over 200 sampled architectures at the search scale.
Many discovered variants outperform the DeltaNet baseline under the same training budget, with the running best improving steadily early in the search and reaching 40.29\% compared with 37.03\% for DeltaNet (+3.26 percentage points).

\paragraph{Transfer to the Expanded Scale.}
To verify whether architectures discovered at the search scale transfer when the backbone is scaled up, we take the top 50 candidates by search-scale fitness, verify strict causality (retaining 49 strictly causal architectures), and retrain them for 1B tokens at the expanded scale.
Table~\ref{tab:local_architecture_results} highlights six representative candidates, with structural diagrams and analysis of representative discoveries provided in Appendix~\ref{app:nas-details} (Figure~\ref{fig:arch-cases-combined}).
Across all 49 strictly causal transferred candidates, every architecture outperforms the DeltaNet baseline under the shared training and evaluation protocol, and the strongest candidates also surpass Gated DeltaNet.
Overall, these results demonstrate that \ourmethod{} can effectively perform machine learning architecture discovery and produce structural improvements that carry over beyond the small-scale search regime.

\begin{table}[t]
\centering
\caption{Component ablation on the Circle Packing problem, where higher sum of radii is better. Each entry reports the mean and standard deviation over three independent searches with a budget of 100 sampling nodes, and Best denotes the highest sum of radii found across the three runs. A check mark indicates that the corresponding component is enabled, and a cross indicates that it is disabled.}
\label{tab:circle-packing-ablation-components}
\small
\setlength{\tabcolsep}{4pt}
\resizebox{\linewidth}{!}{%
\begin{tabular}{lccccc cc}
\toprule
Variant & \makecell{Retrieval\\tools} & BGM & \makecell{Proposal\\selection} & \makecell{Proposal\\review} & \makecell{Proposal\\generation} & Mean $\pm$ Std & Best \\
\midrule
Full Method & \ding{51} & \ding{51} & \ding{51} & \ding{51} & \ding{51} & $2.635983085_{\pm 3.2\times10^{-12}}$ & 2.635983085 \\
No Retrieval            & \ding{55} & \ding{51} & \ding{51} & \ding{51} & \ding{51} & $2.625323788_{\pm 1.9\times10^{-2}}$ & 2.635983085 \\

\midrule
Enforce BGM             & \ding{51} & \ding{55} & \ding{51} & \ding{51} & \ding{51} & $2.634565447_{\pm 2.5\times10^{-3}}$ & 2.635983085 \\
No Proposal Selection   & \ding{51} & \ding{55} & \ding{55} & \ding{51} & \ding{51} & $2.632723414_{\pm 2.8\times10^{-3}}$ & 2.635983063 \\
No Proposal Review      & \ding{51} & \ding{55} & \ding{55} & \ding{55} & \ding{51} & $2.628709665_{\pm 5.1\times10^{-3}}$ & 2.633098437 \\
No Proposal Generation  & \ding{51} & \ding{55} & \ding{55} & \ding{55} & \ding{55} & $2.626714149_{\pm 3.4\times10^{-3}}$ & 2.629868052 \\
\bottomrule
\end{tabular}
}%
\end{table}

\subsection{Ablation Studies and Sensitivity Analysis}
In this section, we perform ablation studies on major components of our search framework, as well as conduct sensitivity analysis on hyperparameter settings and choice of LLMs.

\subsubsection{Contributions of Individual Components}
To assess the cumulative contribution of each component in \ourmethod{}, we conduct a progressive component ablation on Circle Packing, with results summarized in Table~\ref{tab:circle-packing-ablation-components}.
The full framework achieves the highest mean performance with near-zero variance, consistently converging to the best-known solution across runs.
\begin{itemize}[leftmargin=*]
    \item \textbf{Removing Retrieval Tools:} Disabling the retrieval tools produces the sharpest drop in mean score and the largest jump in variance. Without actively consulting prior trials and implementations, the proposer easily loses track of proven solver structures and repeats unstable edits.
    \item \textbf{Removing \mem{}:} Disabling Branch--Global Memory lowers the mean score and increases run-to-run variance, as the search can no longer distill cross-branch experience or steer away from recurring low-yield patterns.
    \item \textbf{Removing Proposal Selection:} Further removing quality--novelty proposal selection reduces mean performance and prevents runs from reaching the full optimum. A likely cause is that redundant or overly similar proposals enter sandbox evaluation without diversity-aware filtering, lowering effective sample efficiency.
    \item \textbf{Removing Proposal Review:} Eliminating pre-evaluation proposal review causes a pronounced decline in both mean and best scores alongside higher variance, indicating that screening out flawed or low-impact plans before execution is critical under a tight evaluation budget.
    \item \textbf{Removing Proposal Generation:} Reverting to direct code generation without explicit hypothesis and plan formulation yields the weakest best solution overall and the lowest mean in the progressive ablation, confirming the benefit of decoupling algorithmic planning from code implementation.
\end{itemize}
Together, these results confirm that each component contributes positively and that combining retrieval, memory, explicit planning, and proposal assessment is necessary for both top solution quality and low variance.
To further verify how \mem{} improves the search process itself, Appendix~\ref{sec:case-study-rubric} presents a controlled rubric-evolution study showing that periodic proposal-review updates substantially strengthen late-stage regression discrimination over a static rubric, while Appendix~\ref{sec:case-study-bgm} traces how cross-branch memory entries are directly reused in subsequent proposals to drive breakthroughs.

\begin{figure}[t]
  \centering
  \begin{subfigure}[t]{0.49\linewidth}
    \centering
    \includegraphics[width=\linewidth]{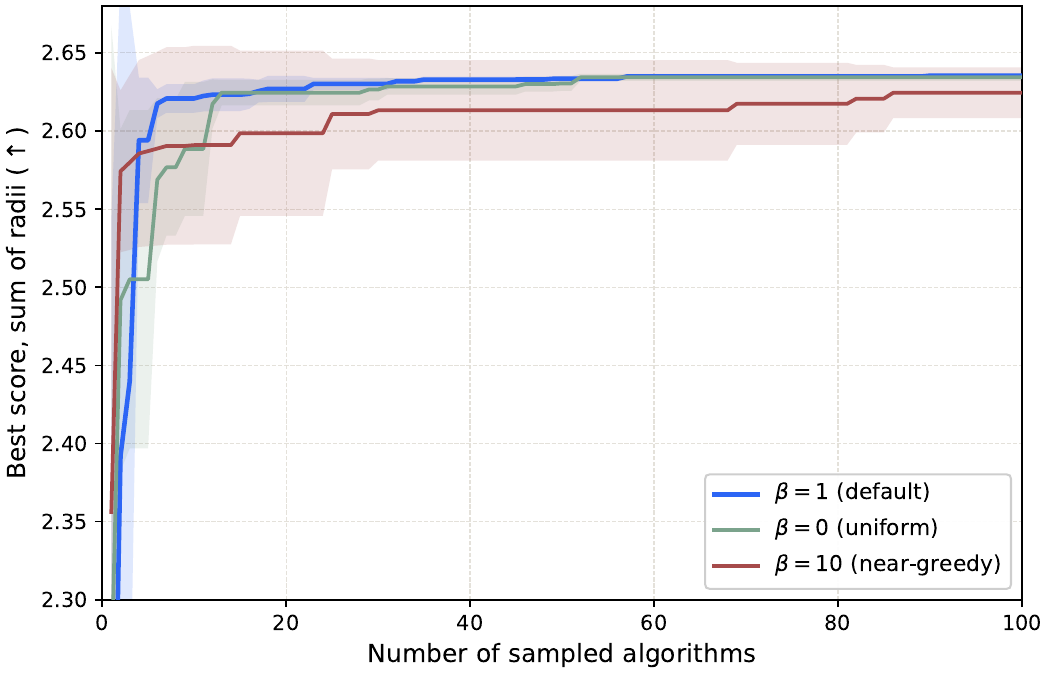}
    \caption{Effect of parent selection strength $\beta$.}
    \label{fig:circle-packing-beta-convergence}
  \end{subfigure}\hfill
  \begin{subfigure}[t]{0.49\linewidth}
    \centering
    \includegraphics[width=\linewidth]{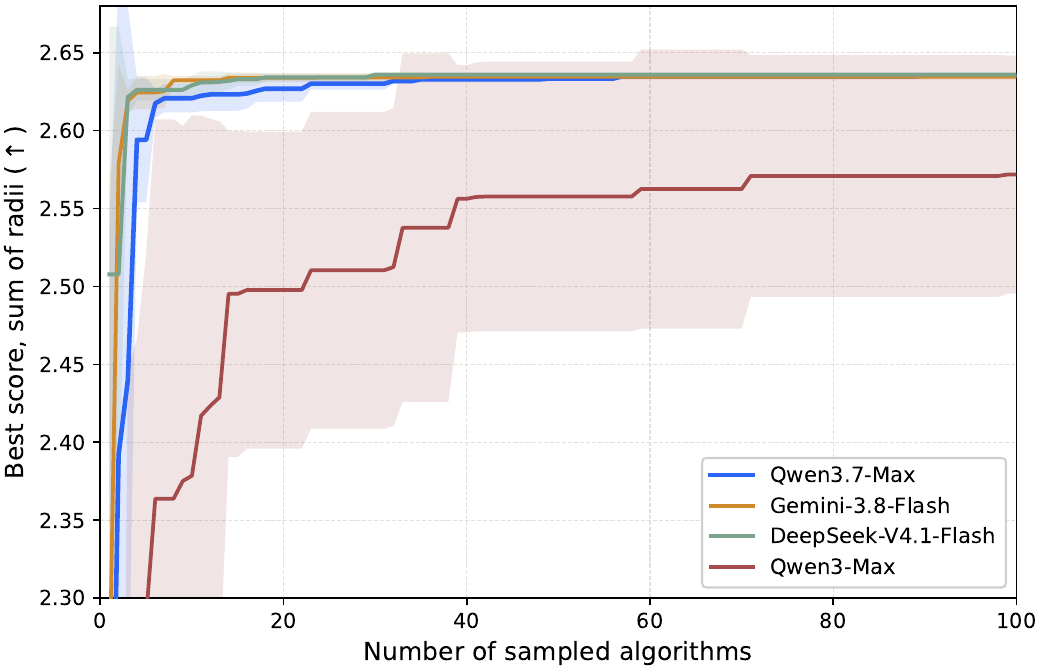}
    \caption{Effect of backbone LLM choice.}
    \label{fig:circle-packing-model-convergence}
  \end{subfigure}
  \caption{Sensitivity analysis on Circle Packing, aggregated over three independent runs. Solid curves show the mean running-best sum of radii over the first 100 sampled algorithms (higher is better), and shaded bands indicate variance across runs. (a) Comparison of parent selection exploitation strength $\beta$. (b) Comparison across backbone LLMs.}
  \label{fig:circle-packing-sensitivity}
\end{figure}

\subsubsection{Sensitivity on LLM Choice and Hyperparameters}
We further examine the sensitivity of \ourmethod{} to the parent-selection exploitation parameter $\beta$, the choice of backbone LLM, and the number of generated proposals $N_{\text{gen}}$ on Circle Packing.

\paragraph{Parent selection strength $\beta$.}
Figure~\ref{fig:circle-packing-sensitivity}(a) compares uniform sampling ($\beta=0$), our default moderate rank preference ($\beta=1$), and near-greedy selection ($\beta=10$) over the first 100 sampled algorithms.
Setting $\beta=1$ converges rapidly to the highest score with tight variance, whereas uniform sampling progresses more slowly in early iterations before catching up.
In contrast, overly aggressive exploitation ($\beta=10$) plateaus noticeably earlier with wider variance, showing that excessive greediness traps the search in local optima and that moderate rank-based pressure strikes a better balance between exploration and exploitation.

\paragraph{Choice of backbone LLM.}
Figure~\ref{fig:circle-packing-sensitivity}(b) evaluates \ourmethod{} across Qwen3.7-Max, Gemini-3.8-Flash, DeepSeek-V4.1-Flash, and Qwen3-Max.
Qwen3.7-Max, Gemini-3.8-Flash, and DeepSeek-V4.1-Flash all converge rapidly within the early search rounds with tight variance, showing that \ourmethod{} generalizes reliably across strong model families.
By comparison, the weaker Qwen3-Max improves much more slowly with wider variance across runs, suggesting that stronger planning and coding capabilities in the backbone LLM directly amplify the sample efficiency of the framework.

\noindent
\begin{minipage}[c]{0.52\linewidth}
\paragraph{Number of generated proposals $N_{\text{gen}}$.}
Table~\ref{tab:circle-packing-n-proposals} compares generating $N_{\text{gen}}=8$ (default) versus $N_{\text{gen}}=16$ candidate proposals per expansion round.
Both settings achieve strong performance, with $N_{\text{gen}}=8$ showing slightly better stability while avoiding the extra per-round LLM cost of doubling the number of generated proposals.
\end{minipage}\hfill
\begin{minipage}[c]{0.45\linewidth}
\centering

\vspace{-0.8em}
\captionof{table}{Sensitivity to $N_{\text{gen}}$ on Circle Packing, aggregated over three independent runs.}

\label{tab:circle-packing-n-proposals}
\small
\setlength{\tabcolsep}{6pt}
\begin{tabular}{ccc}
\toprule
$N_{\text{gen}}$ & Mean & Std \\
\midrule
8 & 2.635983085 & $3.2\times10^{-12}$ \\
16 & 2.635417538 & $9.8\times10^{-4}$ \\
\bottomrule
\end{tabular}
\end{minipage}

Additional case studies illustrating the qualitative and quantitative evolution of the review rubric and Branch--Global Memory are provided in Appendix~\ref{app:case-studies} (Appendix~\ref{sec:case-study-rubric} and Appendix~\ref{sec:case-study-bgm}).

\section{Conclusion}\label{sec:conclusion}
In this paper, we presented \ourmethod{}, a multi-agent self-evolution framework toward sample-efficient recursive self-improvement (RSI) in algorithm synthesis.
\ourmethod{} separates task planning, proposal assessment, and sandboxed implementation on an explicit discovery tree, while Branch--Global Memory (\mem) distills compact local and global search experience and maintains a calibrated task-specific review rubric to progressively refine both proposal generation and proposal assessment.
Experiments across mathematical discovery, combinatorial optimization, and machine learning demonstrate that \ourmethod{} achieves promising results with high sample efficiency.

\bibliography{bibliography}

\clearpage
\appendix
\section{Method Details}\label{app:method}

\subsection{The \ourmethod{} Search Loop}\label{app:algorithm}

Algorithm~\ref{alg:rd-search} summarizes the end-to-end search procedure of \ourmethod{}.
Starting from the task seed $c_0$, the framework initializes the root node $n_0$, the Branch--Global Memory (\mem{}) $\mathcal{M}$, and the initial review rubric $\mathcal{R}_0$, and runs an initial sibling-aware expansion round until at least one valid candidate is attached to the search pool $\mathcal{P}$.
In each subsequent iteration, \ourmethod{} samples a parent node $n$ using rank-based selection, generates a batch of $B$ memory- and retrieval-augmented proposals, and scores each proposal with the reviewer agent under the current rubric $\mathcal{R}$ while filtering out proposals that fail the validity gate ($c^{\mathrm{vr}}=1$).
A Pareto-MMR selector retains at most $K$ proposals balancing reviewed quality and embedding-based novelty, and the developer agent implements and evaluates each retained proposal in an isolated sandbox with bounded repair iterations.
Finally, valid children are attached to the tree, \mem{} updates both branch-level and global search memory from the batch outcomes, the review rubric $\mathcal{R}$ is periodically refined from observed review-versus-outcome discrepancies, and parent saturation is updated before returning the highest-scoring node.

\begin{algorithm}[H]
\caption{The \ourmethod{} search loop}
\label{alg:rd-search}
\begin{algorithmic}[1]
\Require task $\mathcal{A}$ (description, seed $c_0$, evaluator $\mathcal{E}$); budget $N_{\max}$; batch size $B$; retain size $K$
\State install root $n_0$ from $c_0$; $\mathcal{P} \leftarrow \{n_0\}$; initialize \mem{} $\mathcal{M}$ and review rubric $\mathcal{R} \leftarrow \mathcal{R}_0$
\Repeat
  \State generate $B_0$ sibling-aware proposals under $n_0$; develop and evaluate each in parallel
\Until at least one valid initial candidate is attached
\While{the node budget $N_{\max}$ is not exhausted and no termination criterion fires}
  \State $n \leftarrow \textsc{SelectParent}(\mathcal{P})$ \Comment{rank-based sampling}
  \State $\mathcal{C} \leftarrow \emptyset$
  \For{$b = 1, \dots, B$ \textbf{in parallel}}
    \State $p \leftarrow \textsc{Generate}(n, \mathcal{P}, \mathcal{M})$ \Comment{retrieval- and memory-augmented}
    \State $c \leftarrow \textsc{Review}(p, \mathcal{R})$ \Comment{rubric-guided assessment; reject if $c^{\mathrm{vr}} = 1$}
    \State $\mathcal{C} \leftarrow \mathcal{C} \cup \{(p, c)\}$
  \EndFor
  \State $\mathcal{S} \leftarrow \textsc{ParetoMMR}(\mathcal{C}, K, \alpha(\tau))$ \Comment{quality and proposal-embedding novelty}
  \For{$(p, \cdot) \in \mathcal{S}$ \textbf{in parallel}}
    \State $(c, m) \leftarrow \textsc{DevelopAndEvaluate}(n, p)$ \Comment{tool loop, at most $E$ repairs}
  \EndFor
  \State attach valid children to $n$; $\mathcal{P} \leftarrow \mathcal{P} \cup \text{children}$
  \State update branch and global memory in $\mathcal{M}$ from batch outcomes
  \State periodically refine $\mathcal{R} \leftarrow \textsc{UpdateRubric}(\mathcal{R}, \mathcal{M})$ \Comment{from review--outcome discrepancies}
  \State update the saturation state of $n$ \Comment{soft-prune if saturated}
\EndWhile
\State \Return $\arg\max_{n' \in \mathcal{P}} s(n')$
\end{algorithmic}
\end{algorithm}

\subsection{Initial Review Rubric}\label{app:initial-rubric}

At the start of search ($v_0$), before any task-specific rules are distilled by \mem{}, the reviewer agent evaluates each candidate proposal using the generic three-axis review rubric shown below. Each dimension is scored on a $1$--$5$ scale with a grounded rationale, and only $c^{\mathrm{vr}} = 1$ triggers automatic rejection.

\begin{taskbox}{Initial Review Rubric ($v_0$)}
1. expected_impact: Does the change have a plausible causal path to a better score?
   - 5: clearly targets a real bottleneck in the parent's code with a path well above the parent's score; if a similar attempt failed before, this plan fixes the original failure cause.
   - 4: concrete mechanism with a reasonable path to improvement.
   - 3: marginal or uncertain; the path to a better score is unclear.
   - 2: largely a rename/reformat, or only touches paths never measured by the evaluator.
   - 1: a no-op, contradicts the task, or the same idea was tried before and failed and this plan does not fix why it failed.
2. feasibility: Can the plan be implemented directly and run to completion within the task's constraints (output contract, running time, memory)?
   - 5: concrete enough to implement as written, clearly within resource limits.
   - 4: concrete, with low resource risk.
   - 3: mostly feasible, a few details open.
   - 2: partly vague or relies on unverified assumptions.
   - 1: the plan is vague, references code that does not exist, or clearly exceeds the resource limits.
3. validity_risk: Does the proposal respect all hard constraints and the output contract stated in the task description?
   - 5: fully respects every hard constraint, with a safeguard, and the output contract is clearly met.
   - 4: respects constraints; safeguard is weak but controllable.
   - 3: basically compliant, one point to watch.
   - 2: may violate a hard constraint or the safeguard is inadequate.
   - 1: almost certainly violates a hard constraint and produces an invalid result, with no safeguard.
\end{taskbox}

\section{Experimental Details}\label{app:experiments}

\subsection{Linear-Attention Architecture Search Details}\label{app:nas-details}
We use \texttt{Qwen3.7-Max} with low reasoning effort to drive the search-scale architecture search over a budget of 200 sampled candidates on eight NVIDIA H20 GPUs (one GPU per candidate, totaling approximately 16 GPU-days).
Following ASI-Arch~\citep{liu2025alphago}, outer backbone hyperparameters are held fixed across all candidates: the \emph{search scale} uses 8 layers, hidden size 256, 8 attention heads (head dimension 32), sequence length 2048, and a tied 50k GPT-2 BPE vocabulary (nominal 20M DeltaNet setting), while the \emph{expanded scale} uses 24 layers, hidden size 1024, 8 attention heads, and sequence length 2048 (nominal 340M DeltaNet setting), each pretrained on 1B tokens from FineWeb-Edu.
Following ASI-Arch~\citep{liu2025alphago}, each candidate is scored by a composite fitness that combines improvements in final training loss and benchmark accuracy with an LLM-based judge score:
\begin{equation}
F = \sigma\!\left(6\,\mathrm{clip}\!\left(\frac{L_0-L}{0.1L_0},-1,1\right)\right)
  + \sigma\!\left(6\,\mathrm{clip}\!\left(\frac{A-A_0}{0.1A_0},-1,1\right)\right)
  + \frac{J-1}{9},
\label{eq:nas-fitness}
\end{equation}
where $L$ is the final training loss, $A$ is the mean accuracy across the 12-task search evaluation suite, and $L_0=4.5625$ and $A_0=0.2603$ are the DeltaNet baseline values.
The judge score $J\in[1,10]$ evaluates performance, architectural novelty, and complexity, while $\sigma$ denotes the sigmoid function and $\mathrm{clip}(\cdot,-1,1)$ bounds the normalized improvements.

\begin{figure}[t]
  \centering
  \includegraphics[width=0.7\linewidth]{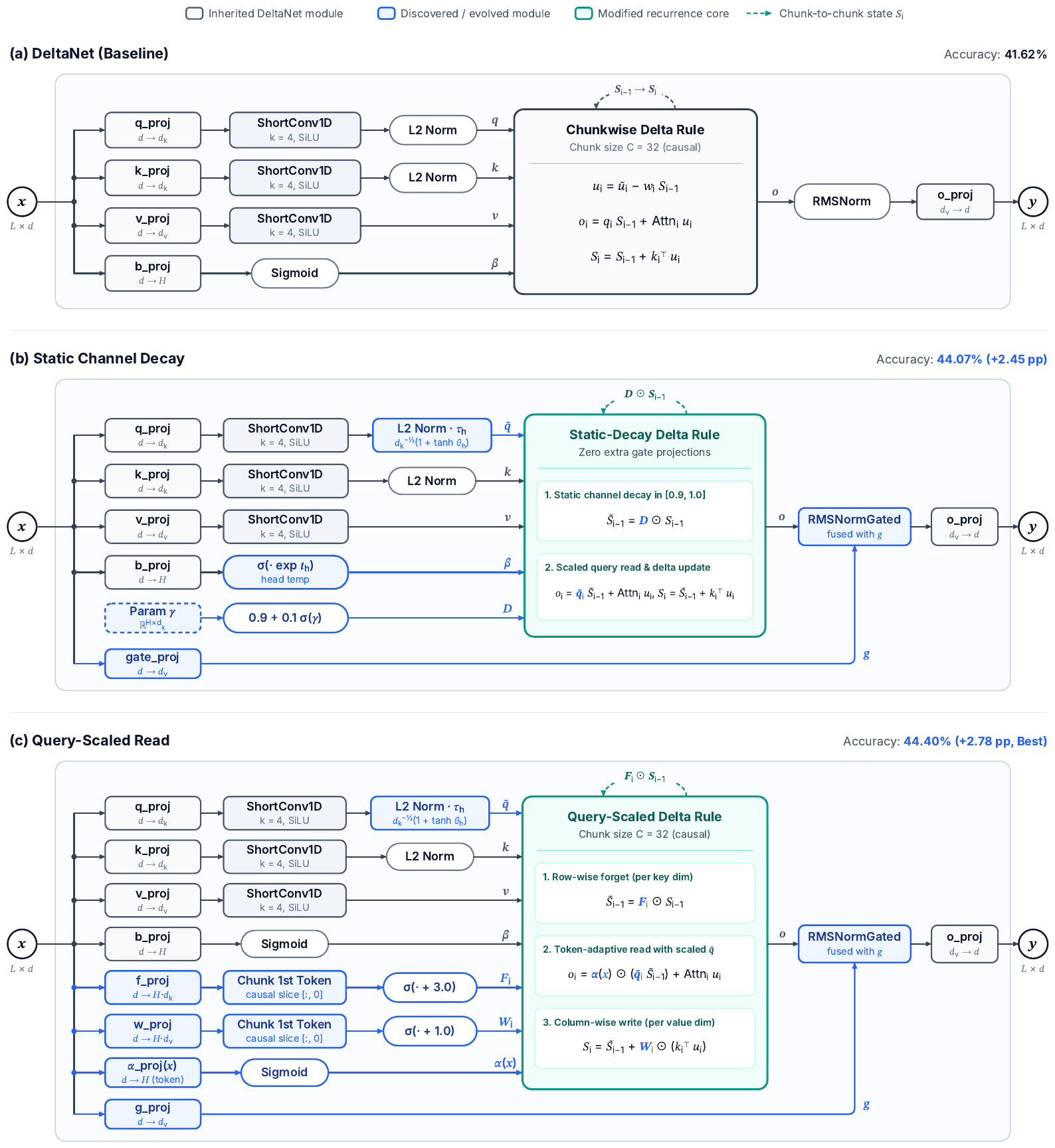}
  \caption{Structural comparison of the DeltaNet baseline and two representative strictly causal architectures discovered by \ourmethod{}. Neutral blocks denote modules inherited from DeltaNet, blue blocks denote newly discovered projections, gates, or scaling operations, and teal frames highlight modified chunkwise recurrence cores.}
  \label{fig:arch-cases-combined}
\end{figure}

\paragraph{Structural case study of discovered architectures.}
To illustrate the structural diversity of the strictly causal linear-attention blocks discovered by \ourmethod{}, Figure~\ref{fig:arch-cases-combined} compares the DeltaNet seed block against two representative architectures from Table~\ref{tab:local_architecture_results}.
Each discovered design modifies a distinct aspect of associative state retention, local--global memory mixing, or query--output scaling while preserving $O(n)$ chunkwise complexity and strict causality:
\emph{Static Channel Decay} (44.07\%, +2.45\,pp) introduces no additional input projections for gating, instead pairing a learned per-head per-channel static decay $D \in [0.9, 1.0]^{H \times d_k}$ with head-wise $\beta$-temperature modulation, query scaling, and gated output normalization.
\emph{Query-Scaled Read} (44.40\%, +2.78\,pp, overall best) combines row-wise forget and column-wise write gates with a token-adaptive recurrent mixing gate $\alpha(x)$ and head-specific query scaling $\tau_h = d_k^{-1/2}(1+\tanh\theta_h)$, achieving the strongest transfer to the expanded scale.

\section{Case Studies}\label{app:case-studies}

\subsection{Case Study: Review Rubric Evolution}\label{sec:case-study-rubric}

To examine how the self-evolving review rubric inside \mem{} behaves in practice and whether it improves proposal assessment over time, we conduct a controlled case study on the Circle Packing problem using DeepSeek-V4.1-Flash across two independent 100-sample searches.
To obtain ground-truth evaluation outcomes for every scored proposal without pre-filtering bias, we use serial single-branch expansion and implement all eight candidates generated per round rather than pruning to the top four.
In each search, the review rubric starts from the generic initial prompt ($v_0$, Appendix~\ref{app:initial-rubric}) and updates every two expansion rounds with a cap of six compact rules.
To isolate the effect of rubric updates from natural search progression, we also run two matched 100-sample control searches with rubric updates disabled, keeping the reviewer fixed at $v_0$ throughout while matching the seed algorithm, LLM backbone, 100-node budget, parent-selection policy, and development/repair pipeline.
In all runs, every proposal is scored strictly using the pre-execution rubric available before that batch is evaluated, while the task evaluator itself remains fixed throughout search.

\begin{figure}[t]
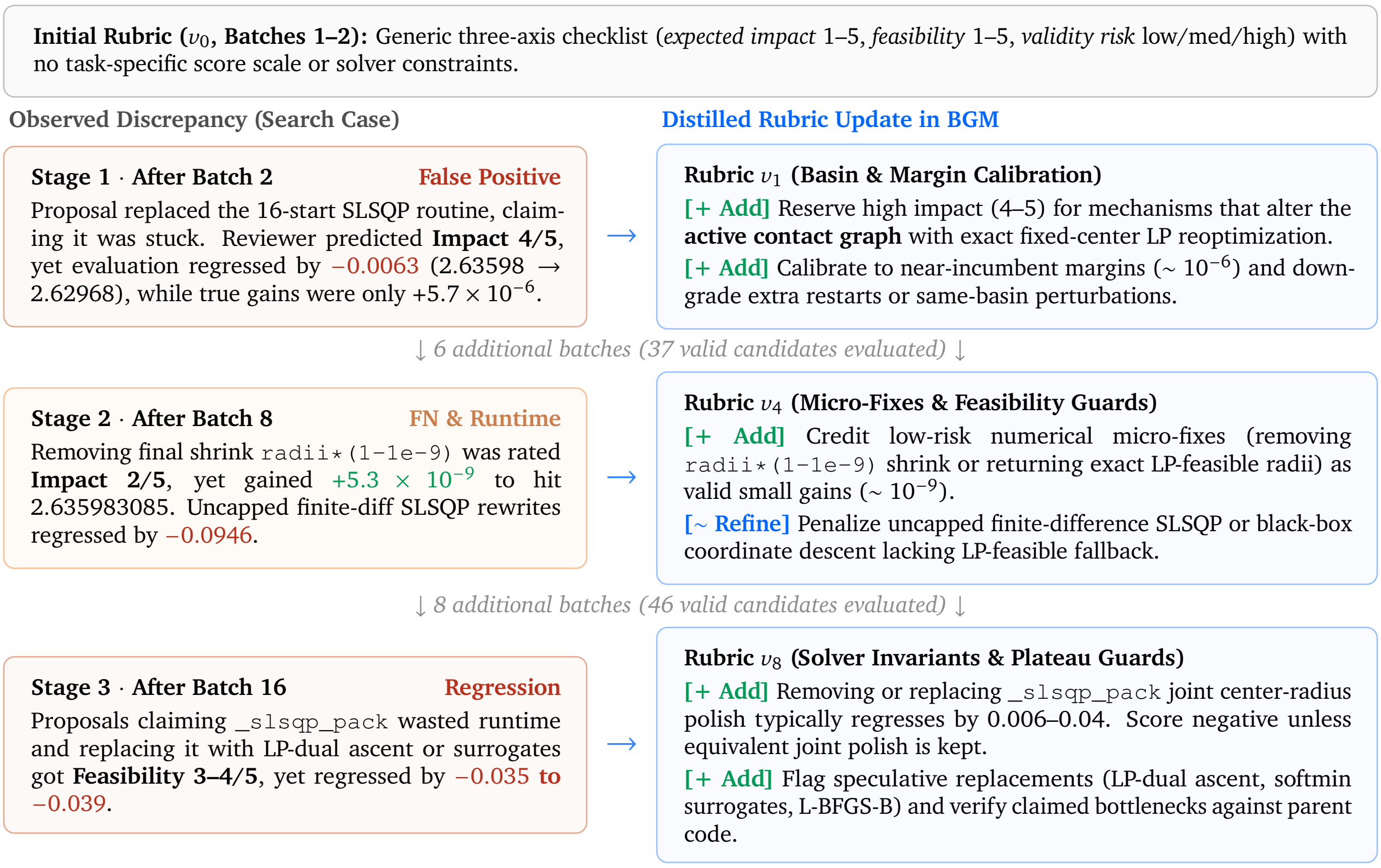

  \centering
  \scriptsize
  \setlength{\parskip}{0pt}

  \begin{tcolorbox}[
    colback=black!2, colframe=black!25, boxrule=0.5pt, arc=1.2mm,
    left=2.5mm, right=2.5mm, top=1.4mm, bottom=1.4mm,
    before skip=0pt, after skip=4pt
  ]
    \textbf{Initial Rubric ($v_0$, Batches 1--2):} Generic three-axis checklist (\emph{expected impact} 1--5, \emph{feasibility} 1--5, \emph{validity risk} low/med/high) with no task-specific score scale or solver constraints.
  \end{tcolorbox}

  \noindent
  \begin{minipage}[t]{0.425\linewidth}
    \hspace{2pt}\textbf{\textcolor{black!70}{Observed Discrepancy (Search Case)}}
  \end{minipage}%
  \hfill
  \begin{minipage}[t]{0.035\linewidth}
    \centering\phantom{$\to$}
  \end{minipage}%
  \hfill
  \begin{minipage}[t]{0.525\linewidth}
    \hspace{2pt}\textbf{\textcolor{ding}{Distilled Rubric Update in \mem{}}}
  \end{minipage}\\[3pt]

  \noindent
  \begin{minipage}[c]{0.425\linewidth}
    \begin{tcolorbox}[
      colback=BrickRed!2, colframe=BrickRed!35, boxrule=0.5pt, arc=1.2mm,
      left=2.2mm, right=2mm, top=1.4mm, bottom=1.4mm, before skip=0pt, after skip=0pt
    ]
      \textbf{Stage 1 $\cdot$ After Batch 2} \hfill \textcolor{BrickRed}{\textbf{False Positive}}\\[2pt]
      Proposal replaced the 16-start SLSQP routine, claiming it was stuck. Reviewer predicted \textbf{Impact 4/5}, yet evaluation regressed by \textcolor{BrickRed}{\textbf{$-0.0063$}} ($2.63598 \to 2.62968$), while true gains were only $+5.7\times 10^{-6}$.
    \end{tcolorbox}
  \end{minipage}%
  \hfill
  \begin{minipage}[c]{0.035\linewidth}
    \centering\textcolor{ding!80}{\normalsize$\rightarrow$}
  \end{minipage}%
  \hfill
  \begin{minipage}[c]{0.525\linewidth}
    \begin{tcolorbox}[
      colback=ding!2.5, colframe=ding!40, boxrule=0.5pt, arc=1.2mm,
      left=2.2mm, right=2mm, top=1.4mm, bottom=1.4mm, before skip=0pt, after skip=0pt
    ]
      \textbf{Rubric $v_1$ (Basin \& Margin Calibration)}\\[2pt]
      \textcolor{ForestGreen}{\textbf{[+ Add]}} Reserve high impact (4--5) for mechanisms that alter the \textbf{active contact graph} with exact fixed-center LP reoptimization.\\[1.5pt]
      \textcolor{ForestGreen}{\textbf{[+ Add]}} Calibrate to near-incumbent margins ($\sim 10^{-6}$) and downgrade extra restarts or same-basin perturbations.
    \end{tcolorbox}
  \end{minipage}

  \vspace{2.5pt}
  \centerline{\textcolor{black!45}{$\downarrow$ \emph{6 additional batches (37 valid candidates evaluated)} $\downarrow$}}
  \vspace{2.5pt}

  \noindent
  \begin{minipage}[c]{0.425\linewidth}
    \begin{tcolorbox}[
      colback=Orange!3, colframe=Orange!45, boxrule=0.5pt, arc=1.2mm,
      left=2.2mm, right=2mm, top=1.4mm, bottom=1.4mm, before skip=0pt, after skip=0pt
    ]
      \textbf{Stage 2 $\cdot$ After Batch 8} \hfill \textcolor{Orange!80!black}{\textbf{FN \& Runtime}}\\[2pt]
      Removing final shrink \texttt{radii*(1-1e-9)} was rated \textbf{Impact 2/5}, yet gained \textcolor{ForestGreen}{\textbf{$+5.3\times 10^{-9}$}} to hit $2.635983085$. Uncapped finite-diff SLSQP rewrites regressed by \textcolor{BrickRed}{\textbf{$-0.0946$}}.
    \end{tcolorbox}
  \end{minipage}%
  \hfill
  \begin{minipage}[c]{0.035\linewidth}
    \centering\textcolor{ding!80}{\normalsize$\rightarrow$}
  \end{minipage}%
  \hfill
  \begin{minipage}[c]{0.525\linewidth}
    \begin{tcolorbox}[
      colback=ding!2.5, colframe=ding!40, boxrule=0.5pt, arc=1.2mm,
      left=2.2mm, right=2mm, top=1.4mm, bottom=1.4mm, before skip=0pt, after skip=0pt
    ]
      \textbf{Rubric $v_4$ (Micro-Fixes \& Feasibility Guards)}\\[2pt]
      \textcolor{ForestGreen}{\textbf{[+ Add]}} Credit low-risk numerical micro-fixes (removing \texttt{radii*(1-1e-9)} shrink or returning exact LP-feasible radii) as valid small gains ($\sim 10^{-9}$).\\[1.5pt]
      \textcolor{ding}{\textbf{[$\sim$ Refine]}} Penalize uncapped finite-difference SLSQP or black-box coordinate descent lacking LP-feasible fallback.
    \end{tcolorbox}
  \end{minipage}

  \vspace{2.5pt}
  \centerline{\textcolor{black!45}{$\downarrow$ \emph{8 additional batches (46 valid candidates evaluated)} $\downarrow$}}
  \vspace{2.5pt}

  \noindent
  \begin{minipage}[c]{0.425\linewidth}
    \begin{tcolorbox}[
      colback=BrickRed!2, colframe=BrickRed!35, boxrule=0.5pt, arc=1.2mm,
      left=2.2mm, right=2mm, top=1.4mm, bottom=1.4mm, before skip=0pt, after skip=0pt
    ]
      \textbf{Stage 3 $\cdot$ After Batch 16} \hfill \textcolor{BrickRed}{\textbf{Regression}}\\[2pt]
      Proposals claiming \texttt{\_slsqp\_pack} wasted runtime and replacing it with LP-dual ascent or surrogates got \textbf{Feasibility 3--4/5}, yet regressed by \textcolor{BrickRed}{\textbf{$-0.035$ to $-0.039$}}.
    \end{tcolorbox}
  \end{minipage}%
  \hfill
  \begin{minipage}[c]{0.035\linewidth}
    \centering\textcolor{ding!80}{\normalsize$\rightarrow$}
  \end{minipage}%
  \hfill
  \begin{minipage}[c]{0.525\linewidth}
    \begin{tcolorbox}[
      colback=ding!2.5, colframe=ding!40, boxrule=0.5pt, arc=1.2mm,
      left=2.2mm, right=2mm, top=1.4mm, bottom=1.4mm, before skip=0pt, after skip=0pt
    ]
      \textbf{Rubric $v_8$ (Solver Invariants \& Plateau Guards)}\\[2pt]
      \textcolor{ForestGreen}{\textbf{[+ Add]}} Removing or replacing \texttt{\_slsqp\_pack} joint center-radius polish typically regresses by $0.006\text{--}0.04$. Score negative unless equivalent joint polish is kept.\\[1.5pt]
      \textcolor{ForestGreen}{\textbf{[+ Add]}} Flag speculative replacements (LP-dual ascent, softmin surrogates, L-BFGS-B) and verify claimed bottlenecks against parent code.
    \end{tcolorbox}
  \end{minipage}

  \caption{Representative evolution of the review rubric on the Circle Packing problem. Starting from a generic three-axis prompt ($v_0$), \mem{} inspects review-versus-outcome discrepancies (left) and updates the proposal-review rules (right) across early ($v_1$), mid ($v_4$), and late ($v_8$) search stages.}
  \label{fig:rubric-evolution}
\end{figure}

\paragraph{Qualitative evolution of rubric rules.}
Figure~\ref{fig:rubric-evolution} illustrates how the review rubric progressively specializes across the search trajectory.
Each update is driven directly by recurring mismatches between reviewer predictions and realized evaluation outcomes.
In the early stage, the generic checklist lacks task-specific score calibration and overestimates ambitious-sounding edits, prompting the rubric to establish realistic improvement margins and separate genuine structural changes from superficial parameter tuning.
In the middle stage, observed false negatives and runtime bottlenecks push the rubric to distinguish low-risk numerical refinements from computationally expensive rewrites.
In the late stage, repeated regressions near convergence lead the rubric to crystallize solver invariants that protect proven optimization components against speculative replacements.
Overall, the rubric evolves from a domain-agnostic checklist into a concise, task-grounded set of screening principles without manual intervention.

\begin{figure}[t]
  \centering
  \begin{subfigure}[t]{0.325\linewidth}
    \centering
    \includegraphics[width=\linewidth]{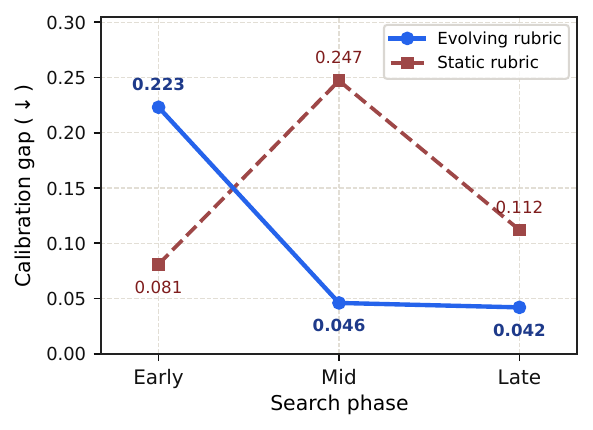}
    \caption{Calibration gap.}
    \label{fig:rubric-cal-gap-cmp}
  \end{subfigure}\hfill
  \begin{subfigure}[t]{0.325\linewidth}
    \centering
    \includegraphics[width=\linewidth]{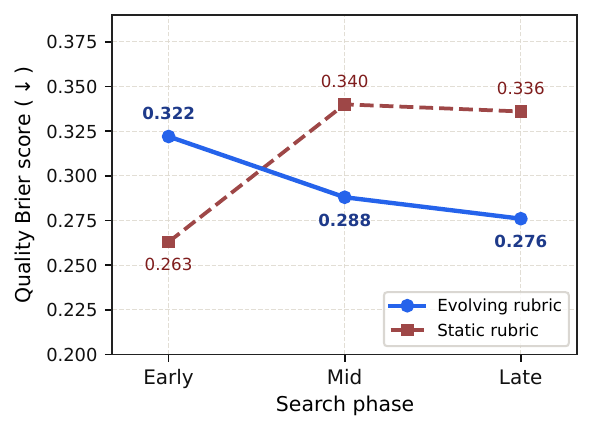}
    \caption{Quality Brier score.}
    \label{fig:rubric-brier-cmp}
  \end{subfigure}\hfill
  \begin{subfigure}[t]{0.325\linewidth}
    \centering
    \includegraphics[width=\linewidth]{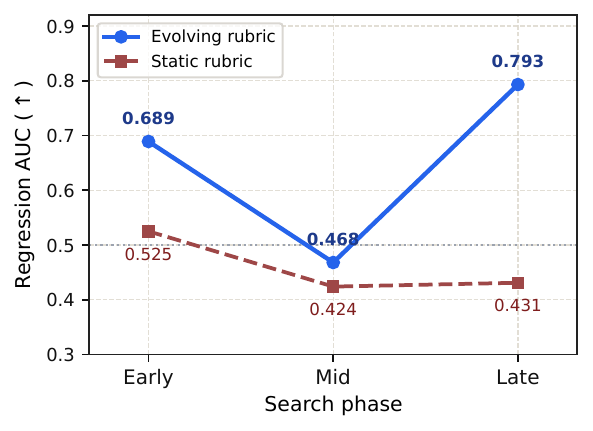}
    \caption{Regression discrimination AUC.}
    \label{fig:rubric-auc-cmp}
  \end{subfigure}
  \caption{Quantitative comparison between an evolving review rubric and a static rubric control on the Circle Packing problem, aggregated over two independent 100-sample runs per setting. Lower values are better in (a)--(b), and higher values are better in (c).}
  \label{fig:rubric-calibration}
\end{figure}

\paragraph{Evaluation metrics.}
To assess review quality without relying on task-specific score thresholds, we measure three complementary metrics.
First, to measure score alignment against realized outcomes, let $y_i = \mathbf{1}[\Delta_i > 0] \in \{0, 1\}$ indicate whether candidate $i$ improves over its parent and $\hat{p}_i = (c^{\mathrm{imp}}_i - 1)/4 \in [0, 1]$ denote its normalized predicted impact.
We compute the \emph{calibration gap} $|\bar{\hat{p}} - \bar{y}|$ between the mean normalized impact score and the empirical improvement rate, together with the \emph{quality Brier score} $\frac{1}{N}\sum_{i=1}^{N} (q_i - y_i)^2$, a Brier-style squared error measuring alignment between the reviewer's composite quality score $q_i \in [0, 1]$ and $y_i$ (lower is better).
Second, to evaluate pairwise ranking discrimination, we report the \emph{regression discrimination AUC}, defined as the area under the ROC curve of $q_i$ for separating non-regressing candidates ($\mathcal{P}$) from regressing candidates ($\mathcal{N}$):
\[
\mathrm{AUC} = \frac{1}{|\mathcal{P}||\mathcal{N}|} \sum_{i \in \mathcal{P}} \sum_{j \in \mathcal{N}} \Big(\mathbf{1}[q_i > q_j] + \tfrac{1}{2}\mathbf{1}[q_i = q_j]\Big),
\]
where higher values indicate stronger ranking separation and $0.5$ corresponds to random ordering.

\paragraph{Quantitative calibration results.}
Figure~\ref{fig:rubric-calibration} compares the evolving review rubric against the static rubric control across the Early, Mid, and Late search phases.
In Figure~\ref{fig:rubric-calibration}(a)--(b), the evolving rubric steadily reduces both the calibration gap ($0.223 \to 0.046 \to 0.042$) and quality Brier score ($0.322 \to 0.288 \to 0.276$) as it corrects early over-optimism, whereas the static rubric exhibits substantially larger errors in the harder middle and late phases ($0.247 / 0.112$ for calibration gap and $0.340 / 0.336$ for Brier score).
In Figure~\ref{fig:rubric-calibration}(c), the evolving rubric achieves strong regression discrimination by the late stage ($\mathrm{AUC} = 0.793$), well above random ordering, whereas the static rubric remains below random in both the middle and late phases ($0.424$ and $0.431$).
Taken together, these controlled results support that periodic rubric updates inside \mem{} help the reviewer adapt to increasingly difficult late-stage candidates rather than degrading as search progresses.

\subsection{Case Study: Branch--Global Memory Evolution}
\label{sec:case-study-bgm}

\begin{figure}[t]
  \centering
  \includegraphics[width=\linewidth]{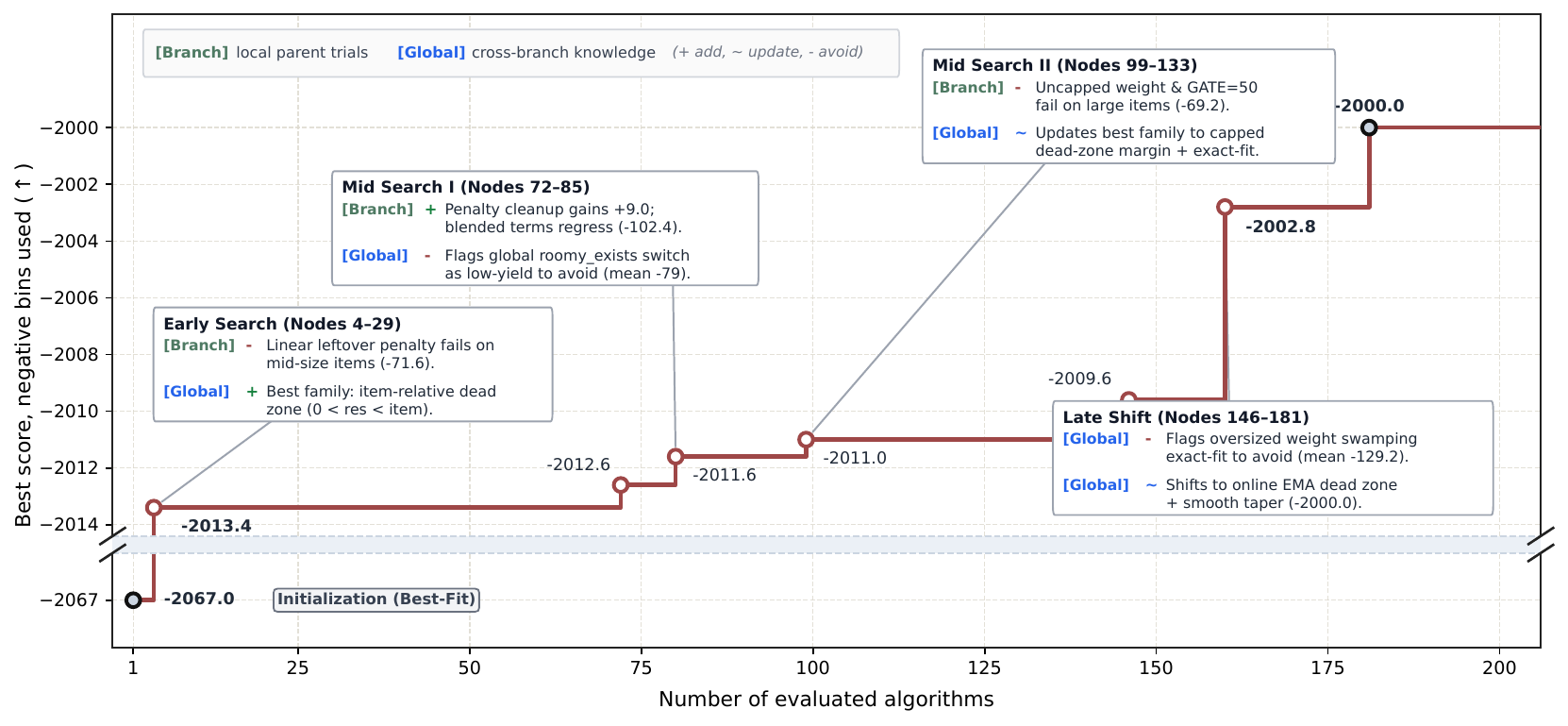}
  \caption{Evolution of Branch--Global Memory (\mem{}) on Online Bin Packing over 200 evaluated algorithms. The curve traces the running-best score across search milestones, with callouts summarizing key updates added, updated, or flagged to avoid in local branch memory (\texttt{[Branch]}) and cross-branch global memory (\texttt{[Global]}) at each stage.}
  \label{fig:bgm-memory-evolution}
\end{figure}

To illustrate how the local and global components of \mem{} evolve alongside algorithm discovery, Figure~\ref{fig:bgm-memory-evolution} traces a 200-sample Online Bin Packing run using DeepSeek-V4.1-Flash with serial tree expansion (expanding one selected parent node per round while maintaining multiple branches in the search tree).
Starting from the pure best-fit baseline (Node~1), the search progresses through several distinct heuristic improvements before converging to an online adaptive priority rule at Node~181.
Along this trajectory, \emph{branch memory} captures local trial outcomes tied to the currently expanded parent, recording both productive refinements (such as cleaning up distorted penalty blends) and specific local failures (such as linear leftover penalties on mid-sized items or uncapped weights on large items).
In parallel, \emph{global memory} aggregates cross-branch experience by maintaining the current best-performing algorithm family and flagging recurring low-yield patterns across the search tree, such as brittle global switches or oversized dead-zone weights that swamp exact-fit rewards.
Together, these two memory layers steer subsequent proposal generation away from repeated dead ends and toward the final heuristic, which combines an online moving-average dead zone, a smooth item-size taper, and explicit exact-fit and alignment bonuses.

\paragraph{Concrete trace of cross-branch memory reuse.}
To verify that entries written into \mem{} are actively reused by the proposer rather than passively logged, we trace the breakthrough at Node~72 ($-2013.4 \to -2012.6$ in Figure~\ref{fig:bgm-memory-evolution}), where the selected parent was a weak branch scoring $-2067.0$ (using only a fixed \texttt{SLIVER=1.0} term):

\begin{tcolorbox}[
  colback=ding!2, colframe=ding!35, boxrule=0.5pt, arc=1.2mm,
  left=2.5mm, right=2.5mm, top=1.8mm, bottom=1.8mm,
  before skip=4pt, after skip=6pt
]
\footnotesize
\textbf{1.\ Prior failures (earlier branches):} Uncapped linear dead-zone penalties with aggressive weights (e.g., coefficient $6.0 \to -2027.4$) and hard global \texttt{roomy\_exists} switches caused severe regressions (mean gain $-79.2$ and $-71.2$).\\[2.5pt]
\textbf{2.\ Written to Global Search Memory (v10, injected before Node~72):} Records the best item-relative dead zone (\texttt{(residual > 0) \& (residual < item)}, \texttt{item < 50}, coef $3.0 \to -2013.4$) alongside explicit low-yield warnings: \emph{``coefficient $6.0 \to -2027.4$ (mean gain $-79.2$)''}, \emph{``linear \texttt{penalty} distorts ranking inside the dead zone (mean gain $-79.0$)''}, and \emph{``\texttt{roomy\_exists} gate is a global on/off switch (mean gain $-71.2$)''}.\\[2.5pt]
\textbf{3.\ Explicit reuse in Node~72's proposal (on a $-2067.0$ parent):} The proposer's hypothesis directly cites this cross-branch evidence, noting that the best recorded branch reached $-2013.4$ while the coefficient-$6.0$ and fixed \texttt{MIN\_USEFUL} variants failed because \emph{``the penalty amplitude \texttt{item - residual} explodes for large items and the gate is a hard on/off switch.''} Guided by this diagnosis, it introduces a capped dead-zone margin (\texttt{CAP=40.0}) with a two-tier weight ($3.0$ for \texttt{item < 50}, $1.0$ otherwise).\\[2.5pt]
\textbf{4.\ Verified execution outcome:} Node~72 improves by \textcolor{ForestGreen}{\textbf{$+54.4$}} over its parent ($-2067.0 \to -2012.6$), sets a new search-wide best over $-2013.4$, and establishes the capped dead-zone family subsequently refined at Nodes~80 ($-2011.6$) and~99 ($-2011.0$).
\end{tcolorbox}

\end{document}